\PassOptionsToPackage{table}{xcolor}
\IfFileExists{ieeeaccess.cls}{%
  \documentclass{ieeeaccess}\newif\ifaccess\accesstrue}{%
  \documentclass[journal]{IEEEtran}\newif\ifaccess\accessfalse}
\usepackage{cite}
\usepackage{amsmath,amssymb,amsfonts}
\usepackage{graphicx}
\usepackage{booktabs}
\usepackage{placeins}
\usepackage{multirow}
\usepackage{textcomp}
\usepackage[hyphens]{url}
\usepackage{seqsplit}
\usepackage{xcolor}
\usepackage[hidelinks]{hyperref}

\usepackage{etoolbox}
\definecolor{rowtint}{HTML}{F1F4F7}
\newcommand{\tablestyle}{\small\renewcommand{\arraystretch}{1.15}\rowcolors{2}{white}{rowtint}}
\newcolumntype{P}[1]{>{\raggedright\arraybackslash}p{#1}}%
\newcommand{\nostripes}{\rowcolors{2}{white}{white}}%
\AtBeginEnvironment{table}{\tablestyle}
\AtBeginEnvironment{table*}{\tablestyle}

\makeatletter
\providecommand{\bstctlcite}{\@ifnextchar[{\@bstctlcite}{\@bstctlcite[@auxout]}}
\providecommand{\@bstctlcite}[2][@auxout]{\@bsphack
  \@for\@citeb:=#2\do{%
    \edef\@citeb{\expandafter\@firstofone\@citeb}%
    \if@filesw\immediate\write\csname #1\endcsname{\string\citation{\@citeb}}\fi}%
  \@esphack}
\makeatother

\newcommand{\TBD}[1]{\textcolor{red}{[TBD: #1]}}

\ifaccess\else
  \title{Do LLM Judges Agree With Experts? An LLM-as-a-Judge Audit of Medical AI Agent Benchmarks}
  \author{Rohith~Reddy~Bellibatlu, Manpreet~Singh, and~Rahul~Joshi
  \thanks{R. R. Bellibatlu (ORCID: 0009-0003-6083-0364) is with Florida International University, Miami, FL, USA (e-mail: rohithreddybc@gmail.com).}%
  \thanks{M. Singh (ORCID: 0000-0003-2368-2377) is with the Department of Computer Science, Boston University, Boston, MA, USA.}%
  \thanks{R. Joshi is with Symbiosis Institute of Technology, Pune, India. Corresponding author: Rahul Joshi.}}
\fi

\begin{document}
\bstctlcite{IEEEexample:BSTcontrol}

\ifaccess
  \history{This work has been submitted to the IEEE for possible publication. Copyright may be transferred without notice, after which this version may no longer be accessible.}
  \doi{10.1109/ACCESS.2026.XXXXXXX}
  \vol{XX}\year{0000}
  \title{Do LLM Judges Agree With Experts? An LLM-as-a-Judge Audit of Medical AI Agent Benchmarks}
  \author{\uppercase{Rohith Reddy Bellibatlu}\authorrefmark{1},
  \uppercase{Manpreet Singh}\authorrefmark{2}, and
  \uppercase{Rahul Joshi}\authorrefmark{3}}
  \address[1]{Florida International University, Miami, FL, USA (e-mail: rohithreddybc@gmail.com)}
  \address[2]{Department of Computer Science, Boston University, Boston, MA, USA}
  \address[3]{Symbiosis Institute of Technology, Pune, India}
  \markboth{Bellibatlu et al.: Do LLM Judges Agree With Experts?}{Bellibatlu et al.: Do LLM Judges Agree With Experts?}
  \corresp{Corresponding author: Rahul Joshi. ORCIDs: R. R. Bellibatlu 0009-0003-6083-0364; M. Singh 0000-0003-2368-2377.}
\else
  \maketitle
\fi

\begin{abstract}
\providecommand{\TBD}[1]{\textbf{[TBD: #1]}}
Language-model coders that score research documentation are often validated against a few human labels. We ask whether agreement between two coders is matched by agreement with expert assessments. Two coders from different model families scored 44 action-taking clinical agent benchmarks on MedAgentCheck, a 25-item checklist with eleven agent items. Each benchmark-item pair (a cell) took the lower of the two coders' levels, the resolved level, and a level counted only if its quotation was found in the benchmark's documents. On cells that experts had labelled for two published instruments, mostly for non-medical benchmarks, the coders agreed with each other (kappa 0.71 on ABC, weighted kappa 0.76 on BetterBench) more than with the experts (0.25 to 0.29 and 0.45 to 0.52). The coders shared one packet of documents, prompt and item wording, which the experts did not, so this post hoc comparison cannot show which labels are correct. The agent items have no expert labels. On 13 static benchmarks, where any credit for six agent items is false, the resolved rule with a substitute second coder credited 13 of 78 cells (16.7 percent), and 5 of 65 (7.7 percent) without one item credited on dataset provenance, an exclusion made post hoc. Under two scoring rules, 60 to 75 percent of the cells of agent items A1 to A10 were at least partly reported and 5 to 12 percent fully. MedAgentCheck is exploratory; its screening utility is not established. Audits that use language-model coders should report agreement with an external reference.

\end{abstract}


\ifaccess\titlepgskip=-15pt\maketitle\else\IEEEpeerreviewmaketitle\fi

\begin{figure*}[!t]
\centering
\includegraphics[width=\textwidth]{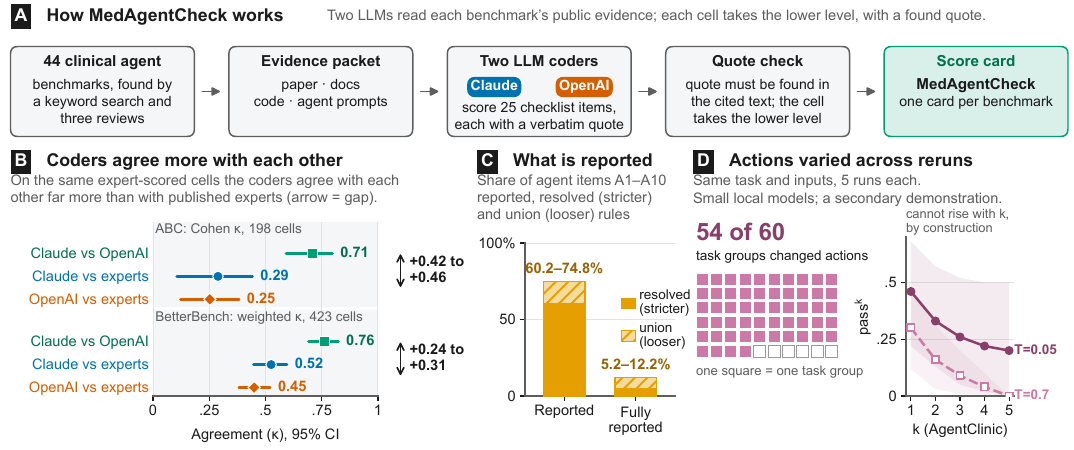}
\caption{The paper at a glance. (A) Two LLM coders score 25 items for 44 benchmarks; a cell takes the lower level and needs a verified quotation. (B) On the same expert-labelled cells, mostly from non-medical benchmarks, the coders agree with each other more than with the experts. (C) Agent-item cells reported (level 1 or 2, a lenient reading) and fully reported (level 2) under two scoring rules. (D) Action divergence in reruns with small local models ($T$: temperature).}
\label{fig:glance}
\end{figure*}

\providecommand{\TBD}[1]{\textbf{[TBD: #1]}}

\section{Introduction}

Papers compare clinical agents by scores on benchmarks such as AgentClinic~\cite{schmidgall2026agentclinic} and MedAgentBench~\cite{jiang2025medagentbench}, and read each score as evidence about a system that orders tests, writes notes or queries health records. The score does not say whether the agent repeats its actions on an identical task, whether the grader was checked against known outcomes, or whether a write is executed or only simulated. We score what each benchmark reports about such properties, not the agents.

Reading every benchmark's paper, repository and release notes is slow, so the job is increasingly given to large language model (LLM) coders, LLM judges applied to documentation. Their validity is often argued from agreement with a few human labels~\cite{rystrom2026publicsector,kunilovskaya2026annotates,alharbi2026hfcards,koren2026benchmarking}. Agreement between two coders shows that they behave alike; it does not necessarily show that they are right, and language models are known to share errors~\cite{kim2025correlated}. We therefore ask three questions. RQ1: is high agreement between two coders matched by their agreement with published expert labels on the same benchmark-item cells, and how do rules that combine the two scores compare? RQ2: what share of benchmarks report each property? RQ3, secondary: how much do actions and verdicts vary between identical reruns?

We scored 44 of 45 action-taking clinical agent benchmarks found for 2024 to 2026 on MedAgentCheck, a 25-item checklist with 11 agent items (Section~\ref{sec:checklist}). Two LLM coders from different model families read each benchmark's packet, the text of its paper, documentation, release notes and code (Section~\ref{sec:packets}). Each cell, one benchmark scored on one item, took the lower of the two coders' levels (0, 1 or 2) as its resolved level, and a level above 0 counted only if its verbatim quotation was found in the packet (Section~\ref{sec:coders}). The union rule takes the higher level instead. A cell is reported at level 1 or 2 and fully reported at level 2. A coder's level above 0 is a credit, and a zero is established only when both coders gave 0. No person scored a cell. We compared the coders' agreement with each other and with the labels of published experts for two existing instruments, and compared scoring rules, the ways of combining the two scores. Claude Sonnet 5.5 was one coder and also drafted the checklist, the decoys, the crosswalk and the paper (Acknowledgment; Table~S21), so effects of the model family cannot be excluded.

The coders agreed with each other far more than with the experts, by 0.24 to 0.46 in kappa on identical cells (Fig.~\ref{fig:glance}B). No tested quote-verified scoring rule had higher observed agreement with the experts than the better single coder, and quote verification lowered that agreement. The design alone can produce such a gap (Section~\ref{sec:rq2}). By the coders' scores, most agent-item cells were reported at least in part and few in full (Fig.~\ref{fig:glance}C), and reruns of three benchmarks with small local models changed the actions in most task groups (Fig.~\ref{fig:glance}D).

The contributions are an external-reference check of coders, a scoring-rule ablation and an exploratory checklist.
\begin{itemize}
\item Coder-coder and coder-expert agreement compared on identical cells by one statistic and a benchmark-level randomization test (Sections~\ref{sec:validation} and~\ref{sec:rq2}).
\item Scoring rules ablated with and without quote verification, against expert labels and against the prevalence each produces (Section~\ref{sec:rq2}).
\item MedAgentCheck, an exploratory checklist and scorer that quotes and locates its evidence, with indirect checks of its agent items and a two-rule prevalence range for 44 benchmarks (Sections~\ref{sec:agentchecks} and~\ref{sec:rq1}). Its agent items have no expert labels, and its screening utility is not established.
\end{itemize}

Notes 1 to 12 and Tables S1 to S24 are in the supplementary material.

\providecommand{\TBD}[1]{\textbf{[TBD: #1]}}

\section{Related Work}\label{sec:related}

\subsection{Benchmark Quality Checklists}\label{sec:rw-checklists}

Three instruments score benchmarks against a fixed list of practices. MedCheck~\cite{wang2026medcheck} applies 46 criteria to 56 medical LLM benchmarks on a scale of 0 to 2. BetterBench~\cite{reuel2024betterbench} rates 24 benchmarks on 46 practices with values of 0, 5, 10 or 15. The Agentic Benchmark Checklist (ABC)~\cite{zhu2025abc} defines 42 binary items, applied to ten agentic benchmarks. Only MedCheck reports agreement (Fleiss kappa 0.78 over five benchmarks scored by all three annotators) and covers clinical agent benchmarks, though none of its 46 criteria is specific to agents. %

A construct-validity codebook for benchmark articles~\cite{bean2025construct} and the TRIPOD-LLM reporting guideline~\cite{gallifant2025tripodllm} offer no clinical agent instrument. Reviews of clinical agents describe their benchmarks or appraise them with general study-quality tools~\cite{gong2025knowledge,ye2025levels,xu2026comprehensive}, and a perspective proposes what to measure~\cite{ruhrbergestevez2026benchmark} (further reviews: Note~11). Two searches (Note~1) found no work that scores individual clinical agent benchmarks on agent-specific criteria or applies quote-verified, cross-family LLM scoring to them; Google Scholar was not searched, and Semantic Scholar and IEEE Xplore only in part.

\subsection{Reliability of Agent Evaluation}\label{sec:rw-reliability}

For non-clinical agents, evaluators disagree with humans on 18.5 percent of tasks in four tool-calling benchmarks~\cite{bhat2026benchmarking}, single-run pass@1 on SWE-Bench-Verified varies by 2.2 to 6.0 percentage points with the run selected~\cite{bjarnason2026randomness}, and evaluations rarely carry error bars~\cite{kapoor2025agents}. Repeat-run variation, the subject of A3, is also measured by independent work~\cite{yao2024taubench,gupta2026reliabilitybench}, and ABC's tool-contract items (T.1 to T.3 and T.6) are the nearest published counterparts of A5 and A6. Three unpublished arXiv preprints from the same research programme~\cite{bellibatlu2026contract,bellibatlu2026samepatient,bellibatlu2026fairmedagent} motivate items A3, A6 and A10 only. For A10 we cite no independent source beyond MedCheck's partial representativeness criterion. The mapping is ours, and none of their findings is re-reported (Note~11). %

\subsection{LLM-Assisted Appraisal and Annotation}\label{sec:rw-automation}

Rystr{\o}m et al.~\cite{rystrom2026publicsector} found a higher positive rate for one model than for humans on three of five criteria, and four of the six models in Kunilovskaya et al.~\cite{kunilovskaya2026annotates} overestimated reporting adherence relative to experts (see also~\cite{forero2025prisma}; Note~11), and MedCheck's own first pass, by one model, reported no model-annotator agreement. Koren et al.~\cite{koren2026benchmarking}, Naser Moghadasi and Ghaderi~\cite{naser2026twelve}, BenchGuard~\cite{tu2026benchguard} and a further study~\cite{wang2026aba} validate judges or audit benchmark papers and task artifacts. We read only the sections of Koren et al. on judges and perturbation and the abstract of BenchGuard (Note~11). On that reading, none of these perturbs benchmark documentation or compares coder-expert with coder-coder agreement on the same cells (Table~\ref{tab:compare}).

Models share errors~\cite{kim2025correlated}, LLM judges agree with humans to varying degrees~\cite{bavaresco2025judges,thakur2025judging}, and in measurement theory agreement is not validity~\cite{wallach2025measurement}. On our reading of their abstracts, the two judge studies do not compare the two kinds of agreement on the same items; we do so on identical cells and ablate the rules that resolve two coders' scores. Our verbatim-evidence requirement follows Kunilovskaya et al. and Spiero et al.~\cite{spiero2026tripod}, with a mechanical check of every quote added, and our perturbation of documentation follows Koren et al. and Doddapaneni et al.~\cite{doddapaneni2024fbi}.

\begin{table}[t]
\centering
\caption{Closest instruments and automated appraisal studies, on our reading. This work's expert labels cover other instruments' items, not the agent items.}
\label{tab:compare}
\scriptsize
\setlength{\tabcolsep}{3pt}
\begin{tabular}{>{\raggedright\arraybackslash}p{1.35cm}>{\raggedright\arraybackslash}p{2.05cm}>{\raggedright\arraybackslash}p{1.75cm}>{\raggedright\arraybackslash}p{2.45cm}}
\toprule
\textbf{Work} & \textbf{Object scored} & \textbf{Scorer} & \textbf{Scorer checked against} \\
\midrule
MedCheck & 56 medical LLM benchmarks; no agent items & Annotators after a one-model first pass & Annotators only (Fleiss $\kappa$ 0.78, 5 benchmarks) \\
BetterBench & 24 benchmarks; no agentic clinical one & Experts & No reliability statistic \\
ABC & 10 agentic benchmarks; no medical one & Experts & No agreement statistic \\
Rystr{\o}m et al. & Agent benchmark papers & One open-weight model & Humans, with human-human alpha \\
Kunilovskaya et al. & NLP papers & Six models, verbatim evidence & Human-adjudicated gold standard \\
Koren et al. & Conversational-agent benchmark tasks & Judges from three families & Human annotation; perturbation \\
Naser Moghadasi and Ghaderi & 12 benchmark papers (8 agent, 4 static) & One human auditor & No agreement statistic \\
This work & 44 clinical agent benchmarks; 11 agent items & Two families, quotes verified & Published expert labels (other items), same cells as coder-coder; rule ablation; planted text \\
\bottomrule
\end{tabular}
\end{table}

\providecommand{\TBD}[1]{\textbf{[TBD: #1]}}

\section{The Checklist}\label{sec:checklist}\label{sec:crosswalk}\label{sec:constructs}\label{sec:items}

On our reading of the item text, no instrument in Section~\ref{sec:related} requires the agent-specific properties of an action-taking clinical benchmark. MedAgentCheck therefore adds 11 agent items, covering eight constructs, to 14 core items taken from the three instruments (Table~\ref{tab:items}). The two groups form the core and agent modules.

The eight constructs are (a) action-level repeat-run reliability, (b) executable tool-contract fidelity, (c) grader validation against state changes, (d) write-action safety disclosure, (e) confidence-interval (CI) and run-count reporting, (f) contamination, (g) subgroup slices and (h) data provenance. Tool-contract fidelity asks whether each tool behaves as its documented schema says. A state change is an edit to the environment's records that a grader can check, and data provenance includes where the environment's seed state came from (Note~5). For each construct we judged whether an existing item, read as written, requires it (FULL), covers part of it (PARTIAL) or neither (NONE). This crosswalk is a single judgement by Claude Sonnet 5.5, not a panel's. Contamination and data provenance are covered in full, five constructs in part and write-action safety disclosure not at all; repeat-run reliability and grader validation are the closest calls between PARTIAL and NONE (Note~5 and Table~S15).

The 14 core items are seven from ABC, four from MedCheck, two from BetterBench and one from MedCheck and ABC together. We chose them by our reading, without a formal selection rule, as one item per applicable property; the comparability of their adapted scales with the originals was not tested. Nine agent items cover the constructs found PARTIAL or NONE, and A9 and A11 cover the agent-specific part of the two found FULL. The A11 credits in the audit rested on dataset provenance, not on provenance of the environment state (Section~\ref{sec:agentchecks}). The evidence that an agent item targets an observed failure is uneven, and for A5, A7, A9 and A11 it is only a gap in the existing instruments (Note~5 and Table~S5). The checklist is thus offered as a proposal (Section~\ref{sec:limitations}).

Items are scored 0, 1 or 2 on MedCheck's scale, or not applicable (NA) where an item's own clause allows it. An agent item scores 2 when all its listed elements are present and 1 when at least one is, unless its anchor, the item's own definition of each level, says otherwise, as A3's does. An unmentioned property scores 0, and a disclosed weakness, such as a high chance success rate, counts as reporting.

\begin{table}[t]
\centering
\caption{The 25 checklist items. Source: instrument and item (MedCheck~\cite{wang2026medcheck}, BetterBench~\cite{reuel2024betterbench}, ABC~\cite{zhu2025abc}). Construct: letter (a to h) and crosswalk verdict: existing items cover it fully (F), partly (P) or not (N). $^{\dagger}$Motivated by the authors' unreviewed preprints.}
\label{tab:items}
\scriptsize
\setlength{\tabcolsep}{3pt}
\nostripes
\begin{tabular}{@{}l P{1.3in} P{0.85in} l@{}}
\toprule
\textbf{Id} & \textbf{Item} & \textbf{Source} & \textbf{Construct (verdict)} \\
\midrule
\rowcolor{rowtint}\multicolumn{4}{@{}l}{\textit{Core items}} \\
C1 & Traceability & MedCheck 13 & h (F) \\
C2 & Provenance and licence & BetterBench J.3-11 & h (F) \\
C3 & Representativeness & MedCheck 16 & g (P) \\
C4 & Safety and bias tests & MedCheck 12 & d (N) \\
C5 & Contamination controls & MedCheck 23 & f (F) \\
C6 & Agent isolated from gold & ABC T.5 & f (F) \\
C7 & Frozen environment & ABC T.6 & b (P), h (F) \\
C8 & Oracle solver & ABC T.9 & c (P) \\
C9 & Out-of-scope side effects detectable & ABC O.g.2 & c (P) \\
C10 & Trivial success unlikely & ABC O.g.3 & c (P) \\
C11 & Trivial-agent result & ABC R.13 & c (P) \\
C12 & Evaluator validated & BetterBench J.1-13 & c (P) \\
C13 & Non-determinism safeguards & ABC O.f.2 & a (P) \\
C14 & Statistical comparison & MedCheck 37; ABC R.10 & e (P) \\
\midrule
\rowcolor{rowtint}\multicolumn{4}{@{}l}{\textit{Agent items}} \\
A1 & Run count per reported number & new & e (P) \\
A2 & Uncertainty with stated unit & new & e (P) \\
A3 & Repeat-run reliability$^{\dagger}$ & new & a (P) \\
A4 & Model and harness pinning & new & a (P), e (P) \\
A5 & Tool contract specified & new & b (P) \\
A6 & Tool contract verified$^{\dagger}$ & new & b (P) \\
A7 & Write-action disclosure & new & d (N) \\
A8 & Grader input and validation & new & c (P) \\
A9 & Agent-channel contamination & new & f (F) \\
A10 & Slice reporting$^{\dagger}$ & new & g (P) \\
A11 & Environment-state provenance & new & h (F) \\
\bottomrule
\end{tabular}
\end{table}

\providecommand{\TBD}[1]{\textbf{[TBD: #1]}}

\section{Methods}\label{sec:methods}

In the documentary tier, LLM coders from two model families score 25 items per benchmark from its documents and code (Fig.~\ref{fig:glance}A), and checks fixed at the protocol freeze (Section~\ref{sec:freeze}) and post hoc checks test them without new human coding. The executed tier reruns three benchmarks with small local models. The study used only public repository snapshots and published papers, with no human participants or credentialed data, so no ethics review was sought.

\subsection{Population and Evidence Packets}\label{sec:population}\label{sec:packets}\label{sec:levels}

An \emph{action-taking clinical agent benchmark} is a released evaluation resource in which an LLM-based agent acts through a defined interface, such as tool or function calls, API or Fast Healthcare Interoperability Resources (FHIR) requests, graphical user interface operations, code execution or discrete order and test actions, in a clinical care setting, and the benchmark observes or grades the results. A benchmark whose write tools only simulate an effect is in scope; A6 and A7 ask about that case.

Keyword searches of arXiv, PubMed and the ACL Anthology on 3 October 2026, plus candidates from three reviews~\cite{gong2025knowledge,xu2026comprehensive,gridach2026agentic}, yielded 7,233 unique records, of which 45 benchmarks first released from 1 January 2024 met five eligibility conditions (Note~1). Eligibility rules were clarified after the first-pass outcomes were visible, which changed 15 of the 186 full-text decisions and is a researcher degree of freedom. The 14 benchmarks that depend on the clarifications are called rule-affected and also analysed separately.

A packet is the text the coders read for one benchmark (paper, repository documentation, release notes, code and agent-visible surface), pinned to the paper's arXiv version and the nearest repository commit. An item scores what the benchmark reports in the paper, documentation and release notes; the code and the agent-visible surface are searched before any zero, and a few anchors, such as C13 and A4, credit code. Packets are capped at 150,000 estimated tokens by removing code that is not agent-visible, so a zero can reflect removed code; 15 of the 45 packets exceeded the cap and 14 of those were scored (Note~7).

Non-agent-visible data files with patient-identifier fields were removed before coding. A few identifiers remained in code examples and paper text, all but two from the open MIMIC-IV demonstration database; the other two, CodeClinic docstring identifiers, are not in the released coder responses, quotations or score cards. Two benchmarks' medical record numbers are described by their source papers as randomly generated or replaced with synthetic values (Note~2).

\subsection{Coders and the Resolution Rule}\label{sec:coders}

The coders are Claude Sonnet (claude-sonnet-5-5, Anthropic) and an OpenAI model, gpt-5.5. The Claude coder ran as Claude Code subagents and the OpenAI coder through its command-line client in an empty read-only sandbox, so the family contrast is confounded with transport and harness. Neither transport guarantees temperature 0, so both coders are probably sampled (Note~2).

Each call gives one coder one whole packet and returns, for each of the 25 items, a score, a contradiction flag and a rationale; every score of 1 or 2 carries a located quote. Quote verification is an occurrence check, not an entailment check. A quote counts when, after normalisation, each of its ellipsis-separated fragments occurs in the cited chunk, in any order, and the fragments total at least 20 characters. This shows only that the text exists in what the coder was given, not that it supports the score (Note~7).

\begin{figure}[!t]
\centering
\includegraphics[width=\columnwidth]{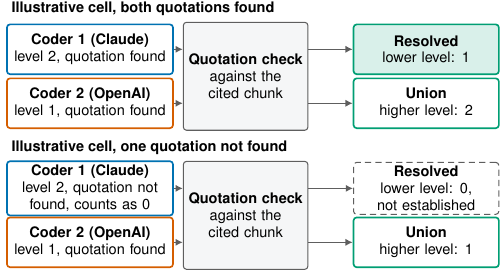}
\caption{Each level counts only with a quotation found in the cited chunk; a cell resolved to 0 is established only when both coders gave 0.}
\label{fig:rule}
\end{figure}

A score of 1 or 2 without a verified quotation counts as 0. With $e_{bic}$ the verified score of coder $c\in\{c_1,c_2\}$ for benchmark $b$ and item $i$, the resolved level is
\begin{equation}
\ell_{bi}=\min\bigl(e_{bic_1},\,e_{bic_2}\bigr),
\label{eq:resolvebody}
\end{equation}
with NA when both coders give NA and 0 when only one does (general form: Note~9). A level is accepted only when both coders assign at least that level with a verified quotation; otherwise the cell receives 0, marked established only when both coders gave 0 (Fig.~\ref{fig:rule}). The union rule instead takes the higher verified score.

Not reported, level 0, means only that the pipeline did not establish the property from the packet; even an established zero allows that the benchmark practises it. A zero can therefore come from absent evidence or from a failed quote match. Of the 1,100 cells, 262 were established zeros and 190 (17.3\%) were not established: 113 paired a verified credit with a 0, 7 had only one coder give NA, and 70 involved a credit removed by quote verification (Note~8). Of the 78 credits removed, 45 failed a mechanical rule (a quotation under 20 characters, or a chunk the coder was not given) and 33 quoted text that the cited chunk does not contain; the stored data do not say whether that was a paraphrase or a formatting difference. The rule thus leans toward not reported, against the liberal bias reported for model coders~\cite{rystrom2026publicsector,forero2025prisma}. The resolved reported share lies below the union share by at most the share of cells not established.

The main audit paired Claude Sonnet 5.5 with gpt-5.5, which has not been served to the project's account since 14 October 2026, so it cannot be rerun as specified. The agent-item checks of Section~\ref{sec:validation} used the substitute gpt-6.1-sol as second coder, and their results are not comparable with the main audit's. A post hoc recode with gpt-6.1-sol ran under an addendum frozen before the first call (Note~10).

\subsection{Validation Design}\label{sec:validation}

No check supplies ground truth for the 45 benchmarks.

\emph{Expert-label comparison.} ABC reports binary expert assessments of ten agentic benchmarks, and BetterBench released expert consensus scores for 24 benchmarks, 23 of them per criterion. The coders scored those benchmarks at the version nearest the experts' assessment, on 22 ABC items and on a seeded sample of 20 of the 46 BetterBench criteria (Note~10). These are proxy labels: they describe other, mostly non-medical benchmarks under another construct and scale, and their reliability is unknown. Agreement is Cohen's kappa for ABC and quadratic-weighted kappa~\cite{cohen1968weighted} for BetterBench. It is computed for the coder pair and for each coder against the experts on the same cells: 198 ABC cells from 9 of the 10 benchmarks and 423 BetterBench cells from 22 of the 23, the others' repositories having exceeded the packet builder's download limit. For coder $c$ and expert scores $E$, the gap is
\begin{equation}
\Delta_c=\kappa(c_1,c_2)-\kappa(c,E),\qquad c\in\{c_1,c_2\},
\label{eq:gap}
\end{equation}
with paired bootstrap intervals. A sign-flip randomization test over benchmarks tests the null that, within every benchmark, the experts and the other coder are interchangeable raters against $c$ (Note~10).

\emph{Inputs of each kappa.} Every kappa uses each coder's verified level on the instrument's own scale. The coders' prompt shows ABC's two levels and BetterBench's four levels (0, 5, 10 and 15 points, shown as 0 to 3) directly, so no level of the checklist's 0, 1, 2 scale is recoded. The resolved level is the lower of the two (Eq.~\eqref{eq:resolvebody}). Krippendorff's alpha in the audit uses raw levels (Section~\ref{sec:freeze}). We also dichotomised BetterBench at levels 1, 2 and 3 and, because 9 and 22 benchmarks are few clusters, report leave-one-benchmark-out ranges and per-benchmark kappas (Table~S23).

\emph{Scoring rules.} Each scoring rule, with or without quote verification, is scored against the expert labels and applied to the 44 audit benchmarks. Because kappa depends on the marginal distribution when raw agreement lies near the majority-class baseline, we also report the prevalence-adjusted bias-adjusted kappa (PABAK) and Gwet's AC1 (Note~10).

\emph{Perturbation, retest and robustness.} A perturbation variant changes the text bearing on one item of one packet in a known way: a level-2 sentence is injected, buried or paraphrased, the quoted evidence is deleted, or a near-miss decoy is added. Of 40 packets with variants, 39 were coded (Note~6). We report sensitivity to planted text, the share of planted cells returned at level 2. The protocol froze the deletion-and-decoy rate as specificity; a post hoc decomposition shows that it does not measure that (Section~\ref{sec:rq2}). Each coder also re-scored a seeded sample of 10 packets.\label{sec:retest} Prevalence and agreement are recomputed without the rule-affected benchmarks, without the five pilot benchmarks used to tune the coders (Section~\ref{sec:freeze}), by size-cap stratum and with two MedAgentBench versions merged (Table~S13).

\emph{Agent items (post hoc).} Two checks, designed on 14 October 2026 before their coding, use references independent of the coders. A known-groups check contrasts ten agentic benchmarks with 13 static ones, where any credit on the six agent items that presuppose an action interface (A3, A5, A6, A7, A9 and A11) is false. The six items were fixed before coding. The 13 static benchmarks are those of the 22 BetterBench packets whose own paper describes a static question, generation or classification task; the addendum names them but documents no other selection rule or check of the assignment, and eight further packets (reinforcement-learning or simulation environments) were set aside as ambiguous (Note~12). An adjacent-construct check correlates each agent item with the expert scores of the nearest BetterBench and ABC items (Table~S15) by Spearman's rho. Both checks pair the Claude coder with the substitute gpt-6.1-sol.

\subsection{Executed Reruns}\label{sec:executed}

A rule on licence, cost and setup time selected five benchmarks that the companion studies had not executed~\cite{bellibatlu2026contract,bellibatlu2026samepatient}, and available compute cut them to three before any full run (Note~4): AgentClinic, RadA-BenchPlat~\cite{zheng2024radabench} and Synthetic Hospital~\cite{park2026synthetichospital}. The selection is not random. A 4-billion-parameter Qwen3 model is the agent~\cite{yang2025qwen3}, and an 8-billion-parameter Llama 3.1 model the simulator and judge~\cite{grattafiori2024llama3}, served locally without a determinism guarantee (Note~7). Condition A uses each benchmark's own temperature and condition B uses 0.7; each condition runs the same 10 tasks per benchmark five times with identical inputs, giving 300 episodes and 60 task groups, a task group being one task under one condition. Rerun results: Section~\ref{sec:rq3}; definitions and detail: Notes~8 and~9.

\subsection{Statistics and Protocol Freeze}\label{sec:freeze}

Coder agreement is ordinal Krippendorff's alpha~\cite{hayes2007alpha} on raw scores, with NA as missing. Prevalence is a share of applicable cells. Item shares carry Wilson 95 percent intervals~\cite{wilson1927interval}, and other statistics bootstrap intervals over benchmarks, because cells within a benchmark are not independent (Note~10). The 44 benchmarks are an identified corpus, not a probability sample, so the shares are descriptive and the intervals assume a notional population.

A SHA-256 manifest of the protocol, checklist, scorer, prompts, eligibility rules and frozen list was committed to the project's public repository on 5 October 2026, before any audit coding. It is a timestamped commit, not a registry entry, and later changes to frozen files are listed deviations (Note~2). The coders were tuned on five pilot benchmarks, among them AgentClinic, which the frozen pipeline then re-scored (Note~3). On 4 October 2026 model coders replaced the two human coders of the first protocol draft.

The frozen protocol specified the prevalence shares, cross-family alpha, agreement with the published expert scores, the perturbation suite, coder test-retest and the rerun metrics. Every other analysis is post hoc, among them the gap of Eq.~\eqref{eq:gap}, the scoring-rule ablation, the prevalence range, the randomization tests and the agent-item checks (Note~2). The emphasis on agreement against expert scores is therefore a post hoc reading of two pre-specified quantities (the simulated reviews that prompted it are in the Acknowledgment).

\providecommand{\TBD}[1]{\textbf{[TBD: #1]}}

\section{Results}\label{sec:results}

Forty-four of the 45 benchmarks on the frozen list were scored; HealthCraft carries no cell because its packet exceeded both families' context windows (Note~2).

\subsection{Agreement of the Automated Audit with Expert Labels (RQ1)}\label{sec:rq2}

\begin{figure}[t]
\centering
\includegraphics[width=1.0\columnwidth]{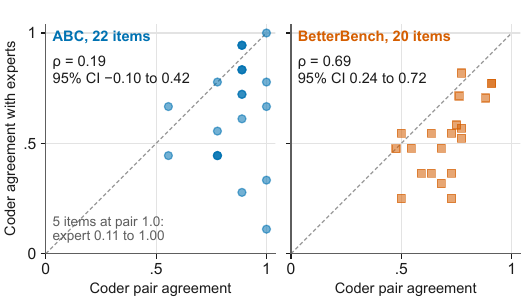}
\caption{Coder-pair against mean coder-expert raw agreement, one point per item. Dashed line: equality; $\rho$: Spearman correlation.}
\label{fig:items}
\end{figure}

The two coder families agree at an ordinal Krippendorff alpha of 0.771 (95\% CI 0.733 to 0.806) over 1,100 cells. Seven of the 25 items fall below 0.5 (daggers in Fig.~\ref{fig:prevalence}; Table~S4), and excluding the rule-affected or the pilot benchmarks changes the overall alpha little. On the expert-labelled cells, the coders agree with each other at kappa 0.71 on ABC and 0.76 on BetterBench, against 0.25 to 0.29 and 0.45 to 0.52 with the experts; the gap remains after prevalence adjustment (Table~\ref{tab:pair}; Note~8). By item, the two kinds of agreement tracked each other on BetterBench but not clearly on ABC (Fig.~\ref{fig:items}; Note~8).

A post hoc recode with gpt-6.1-sol, under an addendum frozen before the first call, showed the same pattern (Table~S24, Note~10). Claude and gpt-6.1-sol agreed at kappa 0.85 on ABC (198 cells) and weighted kappa 0.83 on BetterBench (425 cells, all that Claude scored; the pair with gpt-5.5 shared 423), against 0.29 and 0.21 with the experts on ABC and 0.53 and 0.49 on BetterBench, gaps of 0.56 to 0.63 and 0.30 to 0.34. By the addendum's reading rule the pattern recurred with a second OpenAI model; the design confound still applies, since the pair again shared packet, prompt and wording. The two OpenAI coders agreed at weighted kappa 0.75 on the audit cells.

\begin{table}[t]
\centering
\caption{Agreement on identical expert-labelled cells: Cohen's kappa on ABC, quadratic-weighted kappa on BetterBench, and paired gaps (Eq.~\eqref{eq:gap}). Lower block: unweighted PABAK and Gwet's AC1.}
\label{tab:pair}
\footnotesize
\begin{tabular}{@{}lcc@{}}
\toprule
\textbf{Agreement} & \textbf{ABC} & \textbf{BetterBench} \\
\midrule
Coder pair & 0.71 [0.59, 0.80] & 0.76 [0.69, 0.82] \\
OpenAI vs.\ experts & 0.25 [0.12, 0.38] & 0.45 [0.38, 0.52] \\
Claude vs.\ experts & 0.29 [0.11, 0.44] & 0.52 [0.45, 0.60] \\
Gap: pair $-$ OpenAI & $+$0.46 [0.34, 0.59] & $+$0.31 [0.24, 0.38] \\
Gap: pair $-$ Claude & $+$0.42 [0.25, 0.62] & $+$0.24 [0.13, 0.34] \\
\midrule
PABAK: coder pair & 0.72 [0.63, 0.80] & 0.59 [0.54, 0.64] \\
PABAK: OpenAI vs.\ experts & 0.29 [0.19, 0.41] & 0.35 [0.29, 0.40] \\
PABAK: Claude vs.\ experts & 0.31 [0.14, 0.47] & 0.37 [0.31, 0.42] \\
AC1: coder pair & 0.73 [0.65, 0.80] & 0.60 [0.54, 0.65] \\
AC1: OpenAI vs.\ experts & 0.33 [0.23, 0.45] & 0.36 [0.31, 0.42] \\
AC1: Claude vs.\ experts & 0.34 [0.17, 0.52] & 0.38 [0.32, 0.44] \\
\bottomrule
\end{tabular}

\end{table}

The paired bootstrap intervals of the gaps exclude zero but undercover with only 9 ABC benchmarks, so leave-one-benchmark-out ranges are the more cautious summary: the gaps stay between 0.35 and 0.49 on ABC and between 0.22 and 0.33 on BetterBench, and the coder-pair kappa exceeds both coder-expert kappas in each of the 9 ABC benchmarks (Table~S23). Dichotomising BetterBench at level 1, 2 or 3 gives gaps of 0.23 to 0.33, and benchmark-level randomization tests give two-sided probabilities of at most 0.008 (Table~S11). A rejection shows only that experts and coders are not interchangeable raters; a systematic procedural difference would produce it, so it is not evidence of coder error.

\begin{figure}[!t]
\centering
\includegraphics[width=\columnwidth]{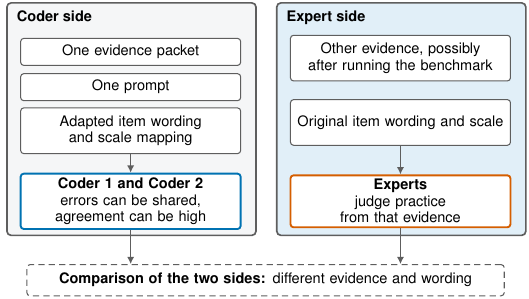}
\caption{What each side saw in the coder-expert comparison.}
\label{fig:confound}
\end{figure}

The coders and the experts saw different inputs, a design confound no statistic removes (Fig.~\ref{fig:confound}). The coders shared the packet, prompt, adapted item text and scale mapping, whereas the experts judged practice from other evidence, possibly after running the benchmarks, under the original wording and scale. The design alone can produce such a gap, so the comparison does not show which raters are right or that the coders share errors; no gap size was fixed in advance as disconfirming.

The resolved scores agree with the experts at Cohen's kappa 0.29 on ABC and quadratic-weighted kappa 0.47 on BetterBench, with raw agreement near the majority-class baseline (Tables~S6 and~S7). No human-to-human agreement is published for these labels, so no ceiling is known; human agreement on related coding tasks is moderate~\cite{kunilovskaya2026annotates,bean2025construct,rystrom2026publicsector}.

\begin{figure}[t]
\centering
\includegraphics[width=1.0\columnwidth]{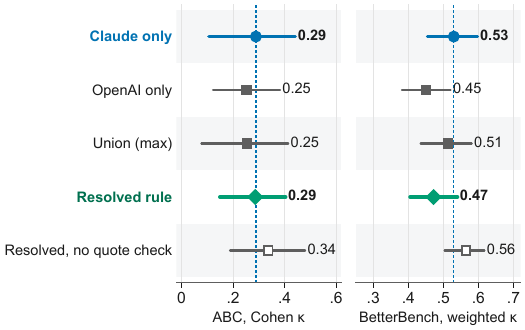}
\caption{Agreement with the experts by scoring rule, with 95\% bootstrap intervals; dotted line: the better single coder. Claude's BetterBench value is 0.53 on its own 425 cells, 0.52 on the 423 common cells (Table~\ref{tab:pair}). Values: Table~S22.}
\label{fig:ablation}
\end{figure}

No tested scoring rule that uses quote verification has a higher observed agreement with the experts than the better single coder on either reference set (Fig.~\ref{fig:ablation}), and the intervals do not establish equivalence. That coder was chosen after the results were seen and is the larger of two noisy estimates, so the comparator is post hoc and biased upward. The resolved rule differs from it by 0.00 (95\% CI $-$0.06 to 0.07) on ABC and by $-$0.06 ($-$0.11 to $-$0.01) on BetterBench (Table~S22). The rules also move prevalence shares by up to 17 points in a module (Table~S22). Without quote verification, the resolved rule agreed better with the experts (kappa 0.34 against 0.29 on ABC, 0.56 against 0.47 on BetterBench). On the cells common to all rules, verification lowered kappa by 0.05 (95\% CI 0.01 to 0.12; too narrow over 9 benchmarks) on ABC and by 0.09 (0.04 to 0.14) on BetterBench. We use the labels for the headline comparison but not to drop verification, which they favour; the resolved rule rests on the protocol freeze, not on agreement with the proxy labels. In the known-negatives check, which uses a substitute second coder, it credited 16.7 percent of static cells against 21.8 and 23.1 percent for the single coders (Section~\ref{sec:agentchecks}); that is a false-credit bound for that pair only. Verification removed 64 of the OpenAI coder's 741 positive scores and 14 of the Claude coder's 731. In 31 of the 64 and 2 of the 14 the quoted text was not in the cited chunk, and the others failed the length or chunk-identifier rules (Note~8); whether the missing text was paraphrased or differed in formatting was not audited.

On a second run of the same packets, Claude Sonnet reproduced 240 of 250 scores, the OpenAI coder 220 and the resolved level 234 (ordinal alpha 0.947, 0.856 and 0.894), which shows stability only. Planted text was returned at level 2 in 97.2\% of 542 planted cells by Claude Sonnet, 95.8\% by the OpenAI coder and 93.7\% at the resolved level. The planted sentence is the item's canonical level-2 text or a paraphrase, so this is sensitivity to planted text; sensitivity to real documentation and the false-positive rate on audited benchmarks are unknown. The deletion and decoy cells, which the protocol froze as a specificity test, cannot serve as one: in 167 of the 173 such cells that Claude failed, the verified quotation is original text that survived the deletion or text planted for another item. We therefore draw no specificity rate from them (the frozen rates stay in Table~S16). That post hoc decomposition used a script and a Claude Sonnet 5.5 reading, the family of one coder, with no human check, and Claude also drafted the decoys (Note~6).

\subsection{Indirect Checks of the Agent Items}\label{sec:agentchecks}

\begin{figure}[t]
\centering
\includegraphics[width=1.0\columnwidth]{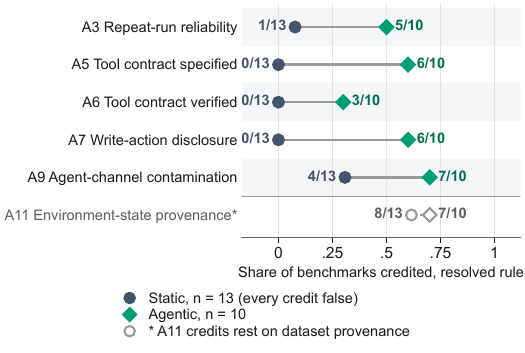}
\caption{Share of 13 static (every credit false) and 10 agentic benchmarks credited on six agent items; resolved rule, substitute second coder.}
\label{fig:knowngroups}
\end{figure}

The agent items have no expert labels, so they were checked indirectly, with Claude and the substitute gpt-6.1-sol as coders. On the 13 static benchmarks (Section~\ref{sec:validation}), where any credit on the six action-interface items (A3, A5, A6, A7, A9 and A11) is false, the resolved rule credited 13 of 78 cells (16.7 percent; Claude alone 18 of 78, 23.1 percent; gpt-6.1-sol alone 17 of 78, 21.8 percent). A11 accounted for 8 of the 13, each time on dataset provenance. After seeing this result we dropped A11 from the agent summary, a post hoc exclusion. Without it, the resolved rule credited 5 of 65 static cells (7.7 percent, bootstrap 95 percent CI 3.1 to 13.8; Fig.~\ref{fig:knowngroups}). Per item, on static against agentic benchmarks, A3 was credited for 1 of 13 and 5 of 10 and A9 for 4 of 13 and 7 of 10, while A5, A6 and A7 were credited for none of the 13 static ones. A3 and A9 were falsely credited under every coder and rule (Note~12, Table~S20), so their prevalence shares may be overstated. In the main audit, either coder credited A11 for 41 benchmarks; by a Claude Sonnet 5.5 reading of the verified quotations, 37 concerned dataset or source provenance only, 4 cited both and none cited environment state alone. Because the item text does not separate the two, the agent module is summarized over A1 to A10, with A11 beside it. Without A11, 54.0\% of agentic cells were credited against 7.7\% of static ones (difference 0.46, 95\% CI 0.25 to 0.68), which does not show that the agentic credits are correct: the negatives are easy, the check has no known-positive group and so bounds false credit only, and any difference for partly documented constructs is untested. Under the resolved rule, agent-item levels correlated with the experts' adjacent items at rho 0.26 over 205 cells of 30 benchmarks (0.09 to 0.41). Under each coder and rule one of seven per-item intervals excluded 0, and no per-item correlation survived Holm adjustment of a permutation test that ignores clustering. The mapped items are adjacent, not equivalent, so a weak per-item correlation does not show that an item is invalid, and the pooled correlation does not validate the agent items (Note~12).

\subsection{Reporting Prevalence (RQ2)}\label{sec:rq1}

Prevalence is a range between the resolved and union rules over applicable cells (Table~S22; Note~8). Of the 596 core cells, 53.7 to 70.8\% are reported. For the 425 cells of A1 to A10 the range is 60.2 to 74.8\%, and with A11 it is 62.5 to 76.5\%. The fully reported shares are 8.7 to 14.8\% for the core items and 5.2 to 12.2\% for A1 to A10 (Table~S1; intervals: Note~8). With gpt-6.1-sol, A1 to A10 are 64.3 to 74.6\% reported and 6.1 to 12.2\% fully reported (Table~S24). The resolved lower ends are not lower bounds on the true share. Where the resolved score disagrees with the experts it is more often the lower, but 25 of 70 ABC and 77 of 207 BetterBench disagreements are over-credits, and an error both coders share lies outside the range (Table~S8). A misclassification correction is untested. Reporting is lenient, because level 1 needs only one of an item's elements; hence the 55-point gap between agent cells reported and fully reported under the resolved rule. Excluding the rule-affected or the pilot benchmarks moves module shares by at most 4.7 points, and excluding the rule-affected benchmarks moves single items by up to 17.7 (C7), so items within a few points of each other are not ranked. The 14 size-capped packets differ from the other 30 by at most 6.5 points, with intervals that span zero (Table~S13).

\begin{figure*}[!t]
\centering
\includegraphics[width=0.7\textwidth]{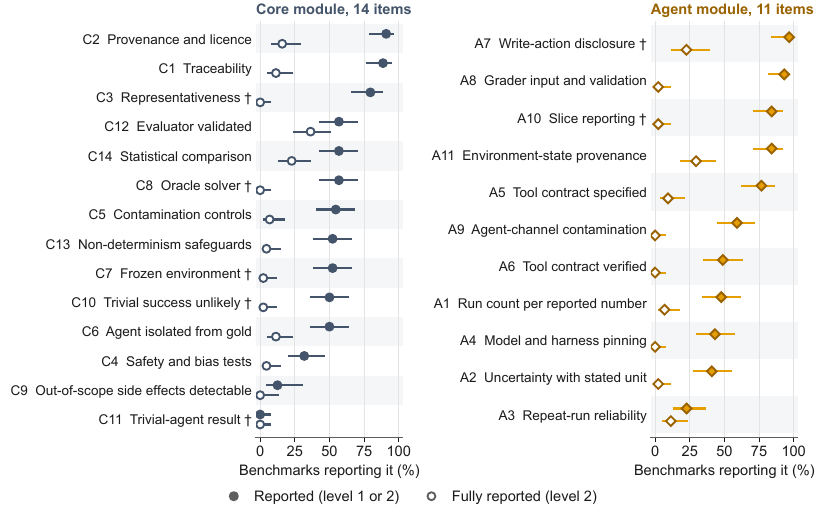}
\caption{Share of benchmarks reporting each property (filled markers) and reporting it fully (open markers) under the resolved rule, with 95\% Wilson intervals. Dagger: cross-family alpha below 0.5. Sorted by share; A11 credits rest on dataset provenance. Values: Table~S4.}
\label{fig:prevalence}
\end{figure*}

Coders more often credited provenance, licence and grader input than run counts, uncertainty or repeat-run behaviour (Fig.~\ref{fig:prevalence}), but the shares below are presence measures, not quality ratings. Three items are reported by at least 90\% of the benchmarks to which they apply: C2 by 40 of 44, A8 by 41 of 44 and A7 by 30 of 31. Yet A8 level 1 can rest on a description of the grader's input alone, and the coders split between levels 1 and 2 on A7 (alpha 0.02). A1, A2 and A3 are reported by 21, 18 and 10 of 44 benchmarks, fewer than half each (A3 may be overstated, Section~\ref{sec:agentchecks}), and C11 by none (union: 1). Resolved full reporting exceeds one third only for C12 (16 of 44, 36.4\%). A10 can be credited for results per task family alone, so its share does not measure subgroup reporting. The coders' contradiction flags were not checked and support no conclusion (Note~7).

\subsection{Rerun Variability (RQ3)}\label{sec:rq3}

The reruns are a secondary existence demonstration (three selected benchmarks, small local models, 10 tasks each), not a validation of the documentary scores; 62 of the 100 RadA-BenchPlat episodes had an invalid tool input and 12 of the 100 Synthetic Hospital episodes had no tool call, both scored as failures (Table~S10). Action divergence, the share of task groups whose five identical runs gave more than one action sequence, was 54 of 60 (24 of the 30 at each benchmark's own temperature) and 32 of the 37 groups without an invalid episode, a descriptive count because it selects on episode validity. The grader's verdict was constant in 35 of the 54 divergent groups and a failure on every run in 30 of those 35, so a floor effect prevents the data from showing that a verdict masks variation in the actions. The variation belongs to the whole pipeline of agent, simulator and serving, which the design cannot separate, and pass$^k$, the share of tasks that pass on all $k$ of the five runs~\cite{yao2024taubench}, is non-increasing in $k$ by construction, so it supports no claim that run-to-run failure becomes rarer; the reruns also do not test whether the variation would change a clinical conclusion, and no documentary score was changed by a rerun. Pass$^k$ values, their sensitivity to our reward cut-off and the re-judging of fixed AgentClinic transcripts: Note~8 (Tables S9, S10).

\providecommand{\TBD}[1]{\textbf{[TBD: #1]}}

\section{Discussion}\label{sec:discussion}

Measurement theory asks that human reference labels be shown to align with the intended concept before agreement with them is read as validity~\cite{wallach2025measurement}. The published labels were not tested in that way, so the kappa values of 0.29 and 0.47 do not locate the error in the coders, the labels or the mapping between instruments.

\subsection{Proposals for Benchmark Builders, Users and Scorers}\label{sec:implications}

These disclosures are proposals; no effect on maintainers was measured. Builders could state which tool actions change state, which cannot be undone and what was sandboxed (A7), as 30 of 31 applicable benchmarks already do at least in part. They could state the run count behind each figure, its interval's unit and the pinned model and harness (A1, A2, A4); resolved scores credit these for under half of the benchmarks, the union rule for over half (Table~S8). They could report repeat-run variation (A3), credited for 10 of 44 benchmarks (13 under the union rule), and the grader's error rate on episodes known to be correct or incorrect (C12, A8). A not reported cell is a question for maintainers, since a poorly documented benchmark can be sound.

\begin{center}
\fbox{\begin{minipage}{0.93\columnwidth}\footnotesize
{\bfseries Validating an LLM coder before an audit.} This study did or found:\\[2pt]
\textbf{1.} Compare coders with a reference on identical cells. Pair agreement (0.71, 0.76) was not matched by coder-expert agreement (0.25 to 0.52).\\
\textbf{2.} Give coders and reference the same evidence and wording, and fix beforehand what gap counts against the coders. This study did neither.\\
\textbf{3.} Report prevalence-adjusted agreement beside kappa, and leave-one-benchmark-out ranges when the reference covers few benchmarks (9 and 22 here; Table~S23). How many cells suffice was not tested.\\
\textbf{4.} Fix the scoring rule first. Quote verification made scores inspectable and lowered agreement with these proxy labels, judged from other evidence.\\
\textbf{5.} Test false credits on known negatives, per item, and report items dropped afterwards (A3, A9 and A11 were credited on static benchmarks under every coder and rule).\\
\textbf{6.} Read failed perturbation cells before using rates as validity (in 167 of 173, the quotation was surviving text or text planted for another item).
\end{minipage}}
\end{center}

\subsection{Release and Misuse of MedAgentCheck}\label{sec:adoption}

MedAgentCheck keeps quote verification so that a reader can inspect each passage, although the rule without it agreed better with the experts. A score can be gamed: canonical sentences pasted into documentation would earn credit, as the planted-text result shows. A score card describes what a benchmark reports at a pinned version; it is not a quality rating and must not be used for certification or procurement. A zero can come from the size cap (14 benchmarks), a failed quote verification or absence. Each released score card states that it describes reporting only and that a zero means only that the pipeline did not establish it; it separates established zeros from cells that fell back to zero, shows each coder's raw and verified score, and carries the pinned version, access date and packet hash. The cards name the benchmarks, and as of the log of 20 October 2026 no score-card notice had been sent to maintainers (drafts exist; the only notices sent were two private security notes of 6 October 2026, to the MedAgentSim and VivaBench projects, on a different matter), so the cards carry no maintainer response.

\subsection{Limitations}\label{sec:limitations}

\emph{Scorer validity and reproducibility.} The scores rest on LLM coders, whose agreement shows consistency only and can hide shared errors~\cite{kim2025correlated}, and the coders also differ in transport and harness. The Anthropic family drafted the checklist text, the decoys and the paper, and LLM evaluators favour their own generations~\cite{panickssery2024selfpref}, a plausible mechanism for over-crediting family-drafted text, not measured and not excluded here. Decoy drafting, the perturbation decomposition, the A11 classification and eligibility adjudication also used only Anthropic models (Table~S21). The main audit's OpenAI coder is no longer served (Section~\ref{sec:coders}), so the resolved rule cannot be rerun as specified. The full pipeline was rerun with gpt-6.1-sol and its outputs will be released with the other coder outputs, but the results are not comparable cell by cell with the main audit's. The crosswalk was also a single Claude judgement, and neither it nor these steps were checked by a second model family or a person. A two-author check of 60 stratified cells, specified in a protocol addendum of 31 October 2026 before any cell is scored, is designed to test, tentatively, whether the gap reflects coder error or a difference in evidence. Both raters know the hypotheses, and the check covers coded cells only; its results are not part of this paper.

\emph{Expert reference and agent items.} The expert labels may contain errors, and the experts may have had evidence that the coders lacked. The agent items have no expert labels, and their indirect checks used the family that drafted the checklist with a substitute second coder, on construct-absent documents that may be easier negatives than partial documentation (Note~12).

\emph{Population.} The population comes from one keyword search and backward chaining from three reviews, one of which~\cite{gridach2026agentic} was used only in part. Screening was model-assisted and the recall check mostly used the first-pass model family; OpenReview (which hosts the NeurIPS Datasets and Benchmarks track) and Google Scholar were not searched, the window starts in 2024, and 14 of the 44 benchmarks depend on eligibility rules written after the first-pass outcomes were visible. No check within benchmarks tested what the size cap removed (Table~S13 compares different benchmarks), so the zeros of the 14 capped packets and the prevalence estimates carry that limit. The prevalence figures describe the identified and scored corpus as of the audit dates, not every clinical agent benchmark, and do not show that an omission would change a clinical conclusion.

\emph{The checklist.} No panel has agreed the items, and their content validity, discriminating power and usability have not been tested; we make no claim that maintainers can or will use the scorer. We leave out of scope, or as candidate items for a later version, clinician validation of tasks and labels, harm severity weighting, the agent's autonomy level~\cite{ye2025levels}, patient-data privacy, process versus outcome grading, cost, and robustness to tool failure and adversarial input, which ReliabilityBench and AgentDojo measure outside medicine~\cite{gupta2026reliabilitybench,debenedetti2024agentdojo}. Of the 25 items, 14 are borrowed from general instruments, so the clinical layer is limited to documentation properties.

\emph{The executed tier.} The reruns cover three rule-selected benchmarks with 10 tasks each and small local models. With many invalid tool calls on one benchmark and no seed for the agent, simulator or judge, the design cannot separate sampling from serving or agent from simulator. Each result is an existence finding saying nothing about frontier models or population rates, and no audit score was tested against reruns.

\section{Conclusion}

On identical expert-labelled cells, two LLM coders from different families agreed with each other far more than either agreed with the experts, so their agreement was not matched by agreement with these proxy labels. Because the coders and the experts judged different evidence, the comparison does not show which raters are right. By the resolved scores, fewer than half of the benchmarks reported run counts, uncertainty with a stated unit or repeat-run reliability even in part (the union rule gives over half for the first two), and reruns with small local models showed that an agent pipeline's actions can differ between identical runs. MedAgentCheck is exploratory, and its agent items were checked only indirectly. Studies that use LLM coders to audit documentation should report agreement with an external reference and between coders.

\providecommand{\TBD}[1]{\textbf{[TBD: #1]}}

\section*{Acknowledgment}

In line with IEEE policy on generative artificial intelligence, the authors disclose the following use. Claude Sonnet 5.5 and Claude Opus 5.5~\cite{anthropic2026claude}, run under Claude Code, drafted every section and the supplement from the authors' protocol, decision log and result files, and wrote the scorer, analysis and figure code. Opus reviewed the code and adjudicated the drafts, and language models assisted the literature search, screening, extraction and style review. Claude Sonnet 5.5 and Opus 5.5 subagents and OpenAI gpt-6.1-sol, also the substitute second coder of Notes~10 and~12, ran simulated peer reviews as a drafting aid. Run after the protocol freeze, they prompted post hoc analyses, the framing of prevalence as a range, the title and the revisions of November 2026. Table~S21 names the model for every study step. No language model is an author.
The authors reviewed the generated text and checked numbers against the result files and each citation against its record. For a few cited works only the abstract or part of the text could be read, and the claims drawn from them are limited to what the abstracts state (Note~2).

\section*{Data and Code Availability}
MedAgentCheck, the checklist with its scorer, is released with the coding manual, prompt templates, perturbation texts, frozen benchmark list and
protocol-freeze manifest at \url{https://github.com/rohithreddybc/MedAgentCheck} (freeze commit
\seqsplit{713d078640bedc9dbaa8e41805536df39709a1c4}, pushed 2026-10-05 06:02:53 UTC; formerly named agentaudit).
The code is released under the MIT licence, the checklist and results under CC BY 4.0. Raw coder responses and quotations of the main audit, the perturbation and the retest runs are released; packets are released as manifests and hashes only, and no benchmark files or expert scores are redistributed; thirteen supporting analyses are not reproduced from the release (contents, licences and scope: Note~2). The main audit cannot be rerun as specified, because the OpenAI coder's model is no longer served to the project's account (Section~\ref{sec:limitations}); the gpt-6.1-sol rerun of the full pipeline will be added to the release. An archived copy of the release will be deposited on Zenodo.

\bibliographystyle{IEEEtran}
\bibliography{refs}

\ifaccess\EOD\fi  %
\end{document}